\documentclass[journal]{IEEEtran}
\usepackage{amsmath,amssymb,amsfonts}
\usepackage{algorithmic}
\usepackage{algorithm}
\usepackage{array}
\usepackage{graphicx}
\usepackage{xcolor}
\usepackage{booktabs}
\usepackage{multirow}
\usepackage{cite}
\usepackage{url}
\usepackage{hyperref}

\hypersetup{hidelinks}

\begin{document}

\title{GWO-SVPIO: STL-Guided Grey Wolf Noise Adaptation
for Quadruped Locomotion}

\author{Mohsen~Omidi, Bryan~Duggan, %~\IEEEmembership{Member,~IEEE,}
       Maria~Chiara~Leva, Brian~Vaughan
\thanks{M.~Omidi and B.~Vaughan are with the Virtual Interactive Research Lab (VIRaL),
Technological University Dublin, Dublin, Ireland.

Corresponding author: \texttt{mohsen.omidi@tudublin.ie}}%
\thanks{This work is supported by the ARISE project.}}

\markboth{IEEE Transactions on Robotics}{}

\maketitle

\begin{abstract}
Safe quadruped locomotion on uncertain terrain requires online adaptation of stochastic exploration without driving the robot toward unsafe states. We present GWO-SVPIO, an STL-guided adaptive exploration framework that tunes the action-noise variance $\sigma^2$ applied around a fixed locomotion policy, using Signal Temporal Logic (STL) robustness as the fitness signal. A Grey Wolf Optimizer (GWO) provides a lightweight, gradient-free instantiation; the framework is optimizer-agnostic and drops onto existing sampling-based controllers without redesign. In simulation on the ANYmal-C quadruped (NVIDIA Newton, 500 scenarios per terrain), GWO-SVPIO achieves mean STL robustness $\bar\rho = +0.140$, $+0.238$, $+0.007$, and $-0.627$ on flat, rough, slope, and slippery terrain, with satisfaction rates of 70.6\,\%, 100\,\%, 73.4\,\%, and 0\,\%. The slippery condition ($\mu = 0.15$) remains unsatisfied by all tested methods, but GWO-SVPIO degrades most gracefully. We distil the GWO expert into a 55,681-parameter network that predicts $\sigma^{*2}$ with $R^2 = 0.62$ in 0.12\,ms on an L40S GPU. On a real Unitree Go2 Air, a command-level deployment over 60 flat-ground trials walks 12.9\,\% farther than the MPPI/Pure-Policy analogue and 6.4\,\% farther than ColoredMPPI while preserving body-height and tilt margins.
\end{abstract}

\begin{IEEEkeywords}
Legged locomotion, sampling-based control, signal temporal logic,
grey wolf optimizer, safe motion planning, STL-guided noise adaptation,
policy distillation.
\end{IEEEkeywords}

\section{Introduction}

Sampling-based model predictive control has become a practical option
for real-time legged locomotion~\cite{williams2017mppi}.
MPPI draws thousands of candidate trajectories from a stochastic policy
and weights them by their running cost.
The quality of the resulting control critically depends on the sampling
covariance: too small a variance causes the planner to exploit locally
and fail to escape poor local optima; too large a variance causes
trajectories to diverge into infeasible regions.

Safety is a separate but equally pressing concern.
Signal Temporal Logic (STL)~\cite{donze2010} provides a formal language
to express timed safety and performance requirements.
Its robustness metric $\rho$ quantifies how far a trajectory is from
violating a specification, making it a natural scalar objective; smooth approximations can be used when differentiability is required.
Positive $\rho$ means the trajectory satisfies the specification;
negative $\rho$ means it violates it, and the magnitude measures how
badly.

Several recent works couple STL with MPPI.
LP-MPPI~\cite{kicki2026} uses a fixed low-pass kernel to smooth the
noise, while ColoredMPPI~\cite{vlahov2024low} learns a coloured noise
spectrum offline.
Neither method adapts its noise parameters online in response to the
current STL robustness, and neither characterises behaviour on
friction-limited terrain.

We close this gap with GWO-SVPIO.
The Grey Wolf Optimizer~\cite{mirjalili2014} is a swarm-intelligence
algorithm inspired by the pack-hunting hierarchy of grey wolves.
Because GWO requires no gradient information and evaluates its objective
through simulation rollouts only, it integrates naturally with the MPPI
rollout engine.

\smallskip\noindent\textbf{Why GWO over alternatives?}
Several optimisers could fill the same role. Bayesian
optimisation~\cite{snoek2012} is sample-efficient, but its
Gaussian-process update has $\mathcal{O}(n^3)$ cost and is hard to fit
inside a tight control cycle. CMA-ES~\cite{hansen2001} is a strong
black-box optimiser for continuous problems, but for a one-dimensional
search variable it reduces to a scalar update with no advantage over
simpler methods. Random search is a valid baseline, but it discards
historical information and converges slowly. GWO sits in a practical
middle ground: it needs no gradient, no surrogate model, and no
covariance matrix; its three-tier $(\alpha, \beta, \delta)$ hierarchy
provides directed exploration without complex bookkeeping; and its
fitness evaluations map directly to the rollouts already running on the
GPU. We treat GWO as one convenient instantiation of an adaptive
exploration principle, not as the focus of the contribution. Any
population-based optimiser with similar complexity could replace it,
and a systematic comparison is left as future work~\cite{liu2024review}.

\begin{figure}[t]
    \centering
    \includegraphics[width=0.95\linewidth]{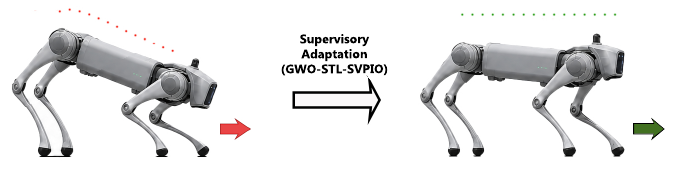}
    \caption{Conceptual illustration of the locomotion adaptation objective considered in this work. Under a fixed high-level velocity command (left), the quadruped may exhibit forward pitching and less consistent motion. With the proposed GWO-STL-SVPIO supervisory adaptation (right), the commanded forward velocity is adjusted online using safety-related state feedback, leading to more stable and better regulated locomotion on flat ground.}
    \label{fig:concept_adaptation}
\end{figure}

A key feature of our evaluation is the inclusion of a slippery terrain
condition ($\mu = 0.15$), which we introduce as a challenging open
benchmark: all methods tested in this study fail to satisfy the STL specification,
yet GWO-SVPIO degrades most gracefully. 
%Figure~\ref{fig:concept_adaptation} provides an intuitive illustration of the main objective of this work. Rather than applying a fixed high-level forward velocity command throughout the motion, the proposed supervisory adaptation strategy adjusts the command online according to safety-related state feedback.
Figure~\ref{fig:concept_adaptation} provides an intuitive illustration of the main objective of this work: replacing a fixed high-level forward command with an online supervisory adaptation mechanism that regulates the command according to safety-related state feedback. The figure is intended to convey the intuition behind the proposed supervisory strategy. The complete framework, including the learned student policy, the supervisory adaptation mechanism, and the STL-based evaluation process, is presented in Section~IV.

\begin{figure*}[t]
\centering
\includegraphics[width=0.7\textwidth]{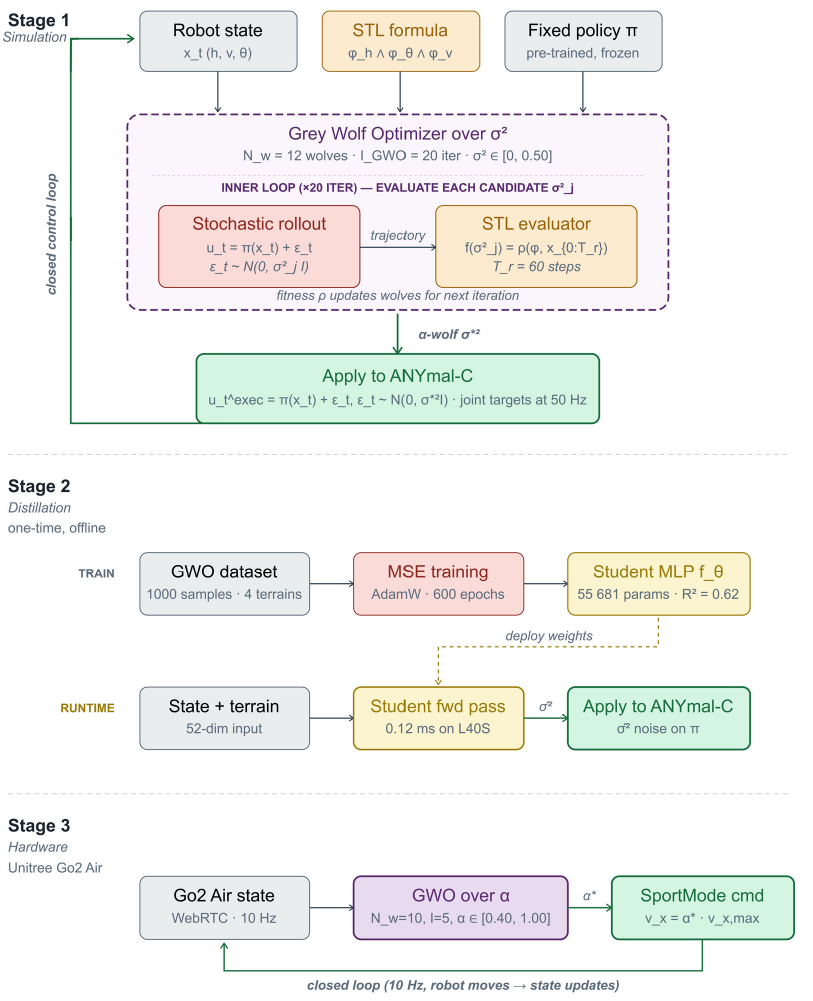}
\caption{GWO-SVPIO system overview. \emph{Stage 1 (Simulation):}
GWO searches online for an action-noise variance $\sigma^2$ that
maximises STL robustness $\rho(\varphi)$ when injected around a
fixed ANYmal-C base policy. The STL evaluator scores each rollout
and feeds the fitness back to the wolf swarm. \emph{Stage 2
(Offline distillation):} high-robustness samples from the GWO expert
dataset are used to train a 55,681-parameter student network that
predicts $\sigma^{*2}$ in 0.12\,ms on an L40S GPU. \emph{Stage 3
(Hardware transfer):} on the Unitree Go2 Air, where only high-level
commands are exposed, the same STL-aware adaptation principle is
implemented as a command-level GWO that optimises a velocity scale
$\alpha \in [0.40,1.00]$ on top of the SportMode interface.}
\label{fig:overview}
\end{figure*}

Fig.~\ref{fig:overview} illustrates the complete GWO-SVPIO pipeline,
showing the online GWO loop, the offline distillation stage, and the
command-level hardware transfer. In the simulation phase, the GWO searches
for an action-noise variance that maximises STL robustness when injected
around a fixed locomotion policy. In the distillation phase, this GWO
knowledge is compressed into a compact student network that predicts the
optimal variance in $0.12$\,ms. On hardware, where only high-level Go2
velocity commands are available, the same STL-guided adaptation principle
is implemented over a command scale $\alpha$.

The main contributions of this paper are as follows.
\begin{enumerate}
\item An \emph{adaptive exploration framework} for STL-guided
locomotion that tunes the action-noise variance $\sigma^2$ online on
top of a fixed quadruped policy. GWO is used as one concrete,
lightweight instantiation; the framework is optimizer-agnostic and
drops onto existing MPPI-style controllers without redesign.
\item An explicit and justified restriction of the search space to
$\sigma^2$ alone, which keeps the search one-dimensional and stable
inside a single control cycle.
\item A simulation benchmark on ANYmal-C over four terrain classes
(flat, rough, slope, slippery) in the NVIDIA Newton physics engine, using
500 GWO optimisation scenarios per terrain.
\item A detailed analysis of the slippery terrain failure mode, including
identification of the violated STL predicate and the friction-limited
regime where no tested method recovers.
\item A neural distillation stage that compresses the GWO expert into a 55,681-parameter MLP predicting $\sigma^{*2}$ in $0.12$\,ms on an L40S GPU.
\item A real-robot validation on the Unitree Go2 Air quadruped, where a
command-level GWO-STL supervisor optimises a velocity scale $\alpha$ and
is compared with MPPI, LP-MPPI, and ColoredMPPI command-level analogues
across $60$ flat-ground trials.
\end{enumerate}

\section{Related Work}

\subsection{MPPI for Legged Locomotion}
Williams et al.~\cite{williams2017mppi} introduced MPPI and demonstrated
it on a wheeled robot.
Ma et al.~\cite{ma2022} extended it to bipedal locomotion.
Fast GPU rollouts~\cite{bhardwaj2022} make MPPI practical at the
frequencies required by legged systems.

\subsection{Coloured and Adaptive Noise in MPPI}
Standard MPPI samples white Gaussian noise.
Lowrey et al.\ observed that temporally correlated noise produces smoother
trajectories~\cite{lowrey2018plan}.
LP-MPPI~\cite{kicki2026} passes the noise through a fixed first-order
low-pass filter with cut-off frequency $f_c = 2$\,Hz.
ColoredMPPI~\cite{vlahov2024low} learns a spectral colouring matrix offline
from demonstration data.
Neither method adapts its noise online during deployment.

\subsection{STL in Robot Planning}
STL robustness as a cost function was first proposed by Donze and
Maler~\cite{donze2010}.
Pant et al.~\cite{pant2017smooth} embedded STL into model predictive control.
Recent work combines STL with MPPI for manipulation~\cite{chen2025cushioncatch} and
vehicle control~\cite{cho2018learning}.

\subsection{Swarm Intelligence for Parameter Adaptation}
Particle swarm optimisation~\cite{kennedy1995} and GWO~\cite{mirjalili2014}
have been used to tune PID and MPC hyperparameters offline.
A comprehensive review of GWO variants and applications is given by
Liu et al.~\cite{liu2024review}, who also document known weaknesses such
as premature convergence on multimodal landscapes and sensitivity to
population size.
Other gradient-free options include Bayesian optimisation~\cite{snoek2012}
and CMA-ES~\cite{hansen2001}. Bayesian optimisation is sample-efficient
but has cubic update cost in the number of past evaluations, which is
hard to support inside a real-time control cycle. CMA-ES adapts a full
covariance matrix and is most useful for higher-dimensional search;
on a one-dimensional variable its extra machinery brings little benefit.
We therefore use GWO as a simple, fast, and population-based optimiser
that fits the budget of online rollouts. To the best of our knowledge,
this is the first framework to use GWO online as an STL-guided stochastic
adapter that tunes sampling noise in response to live STL feedback,
while presenting the optimiser as a replaceable component within a
broader adaptive exploration framework.

\subsection{Knowledge Distillation for Robot Control}
Knowledge distillation~\cite{hinton2015} compresses a complex teacher
model into a lightweight student network.
In robot learning, this idea has been applied to compress RL policies for
embedded deployment~\cite{ross2011} and to transfer simulation-trained
policies to hardware.
Our distillation differs from standard approaches: the teacher is a
search algorithm (GWO) rather than a neural network, and the student
learns a direct mapping from state observations to a stochastic adaptation
parameter, not to control actions. To the best of our knowledge, this is
the first use of knowledge distillation to compress an STL-guided GWO
search for stochastic locomotion adaptation.

\section{Background}

\subsection{Model Predictive Path Integral Control}
MPPI minimises the expected cost $J$ of a trajectory
$\tau = \{u_0, \ldots, u_{T-1}\}$ by importance sampling.
Given $K$ samples $\tau^{(k)} = \bar{u} + \epsilon^{(k)}$ with
$\epsilon^{(k)} \sim \mathcal{N}(0, \Sigma)$, the optimal update is
\begin{equation}
u_t \leftarrow \bar{u}_t +
\frac{\sum_{k=1}^K w^{(k)} \epsilon^{(k)}_t}{\sum_{k=1}^K w^{(k)}},
\quad
w^{(k)} = \exp\!\left(-\frac{S(\tau^{(k)})}{\lambda}\right),
\label{eq:mppi}
\end{equation}
where $S(\cdot)$ is the trajectory cost and $\lambda$ the temperature.
Eq.~\eqref{eq:mppi} provides the sampling-control background for this
paper. The simulation implementation below uses an MPPI-inspired
stochastic policy-improvement layer: instead of replacing the learned
locomotion policy, it perturbs the policy-generated joint targets and
uses STL robustness to select the perturbation variance.

\subsection{Signal Temporal Logic}
An STL formula $\phi$ is evaluated over a signal $x_{0:T}$ to produce
a robustness score $\rho(\phi, x_{0:T}) \in \mathbb{R}$.
Positive $\rho$ indicates satisfaction; negative indicates violation.
We use three predicates for quadruped locomotion.

\smallskip\noindent\textbf{Height.}
The robot centre-of-mass (CoM) height $h$ must stay above
$h_\mathrm{min} = 0.15$\,m:
\begin{equation}
\phi_h = \mathbf{G}_{[0,T]}(h > h_\mathrm{min}).
\end{equation}

\smallskip\noindent\textbf{Body tilt.}
The roll and pitch angles $\theta_r$, $\theta_p$ must remain below
$\theta_\mathrm{max} = 1.50$\,rad:
\begin{equation}
\phi_\theta = \mathbf{G}_{[0,T]}\bigl(|\theta_r| < \theta_\mathrm{max}
\wedge |\theta_p| < \theta_\mathrm{max}\bigr).
\end{equation}

\smallskip\noindent\textbf{Velocity.}
The forward velocity $v$ should reach the target
$v^* = 0.25$\,m/s at least once within $T$ steps:
\begin{equation}
\phi_v = \mathbf{F}_{[0,T]}(v > v^*).
\end{equation}

The composite specification is $\phi = \phi_h \wedge \phi_\theta \wedge
\phi_v$, and we use the smooth approximation
$\tilde\rho = \tanh(\kappa_s \cdot \rho)$ with $\kappa_s = 5.0$ to
prevent numerical saturation.

\subsection{Grey Wolf Optimizer}
GWO models the leadership hierarchy of grey wolf packs.
Three elite individuals, $\alpha$, $\beta$, and $\delta$, guide a
population of $N_w$ wolves.
At iteration $i$ each wolf $j$ updates its position $\mathbf{p}_j$ via
\begin{equation}
\mathbf{p}_j(i+1) = \tfrac{1}{3}\bigl(X_\alpha + X_\beta + X_\delta\bigr),
\label{eq:gwo}
\end{equation}
where $X_\alpha$, $X_\beta$, $X_\delta$ are the encircling positions
computed from the three elite wolves.
The exploration/exploitation balance is controlled by a linearly
decreasing parameter $a \in [2, 0]$.

\section{GWO-SVPIO: Method}\label{method}

\subsection{STL-Guided Stochastic Policy Adaptation}
GWO-SVPIO is designed as an STL-aware stochastic adaptation layer on top
of a fixed quadruped locomotion policy. Let $\pi(x_t)$ denote the nominal
policy action at state $x_t$. In simulation, this nominal action is a
joint-target vector for ANYmal-C. Rather than retraining or replacing
$\pi$, we add Gaussian perturbations around the policy output,
\begin{equation}
    u_t = \pi(x_t) + \epsilon_t, \qquad
    \epsilon_t \sim \mathcal{N}(0, \sigma^2 I),
\end{equation}
and use GWO to select the variance $\sigma^2$ that maximises STL
robustness over a short rollout. The resulting method is MPPI-inspired
because it uses stochastic rollouts to improve the behaviour of a nominal
policy, but the implemented simulation loop adapts only the action-noise
variance and does not perform a full trajectory-level MPPI control update.
This design keeps the method compatible with pre-trained legged
locomotion policies while still allowing online robustness adaptation.

At every optimisation step, GWO maintains a population of $N_w$ wolves.
Each wolf $j$ encodes a candidate variance $\sigma_j^2$. The candidate is
converted to a standard deviation $\sigma_j=\sqrt{\sigma_j^2}$ and used to
roll out the perturbed policy for $T_r$ frames in NVIDIA Newton. The
fitness of wolf $j$ is
\begin{equation}
    f(\sigma_j^2) = \rho\!\left(\phi, x_{0:T_r}^{(j)}\right),
\end{equation}
where $\rho$ is the STL robustness of the resulting trajectory. After
$I_\mathrm{GWO}$ iterations, the alpha wolf provides the selected
variance $\sigma^{*2}$.

\begin{algorithm}
\caption{GWO-SVPIO: STL-guided variance adaptation}
\label{alg:gwo}
\begin{algorithmic}[1]
\REQUIRE State $x_0$, STL formula $\phi$, fixed base policy $\pi$
\STATE Initialise $N_w$ wolves with $\sigma_j^2 \in [\sigma^2_\mathrm{min},\sigma^2_\mathrm{max}]$
\FOR{$i = 1$ \TO $I_\mathrm{GWO}$}
  \FOR{all wolves $j$}
    \STATE Set $\sigma_j \leftarrow \sqrt{\sigma_j^2}$
    \STATE Roll out $u_t = \pi(x_t) + \epsilon_t$, $\epsilon_t \sim \mathcal{N}(0,\sigma_j^2 I)$
    \STATE Evaluate $f_j = \rho(\phi, x_{0:T_r}^{(j)})$
  \ENDFOR
  \STATE Update elites $\alpha$, $\beta$, $\delta$ from top-3 fitness wolves
  \STATE Update all wolves with the GWO position rule in~\eqref{eq:gwo}
\ENDFOR
\STATE $\sigma^{*2} \leftarrow \sigma^2_\alpha$
\RETURN $\sigma^{*2}$, $\rho^*$
\end{algorithmic}
\end{algorithm}

\subsection{Full Deployment Pipeline}
Algorithm~\ref{alg:deploy} summarises the complete pipeline. In
simulation, the selected $\sigma^{*2}$ perturbs the joint targets
produced by the ANYmal-C base policy. In hardware, the same STL-guided
adaptation principle is transferred to the Go2 command space, where GWO
optimises a high-level velocity scale rather than joint-level noise.

\begin{algorithm}
\caption{GWO-SVPIO: simulation and hardware deployment pipeline}
\label{alg:deploy}
\begin{algorithmic}[1]
\REQUIRE Robot state stream, STL parameters
  ($h_\mathrm{min}$, $\theta_\mathrm{max}$, $v^*$, $\kappa_s$)
\STATE Load fixed base policy or native locomotion controller
\LOOP
  \STATE Read current state estimate $x_0$
  \STATE Evaluate candidate stochastic parameter using GWO and STL robustness
  \STATE Simulation: apply selected joint-target noise variance $\sigma^{*2}$
  \STATE Hardware: apply selected velocity scale $\alpha^*$
  \STATE Log selected parameter, STL robustness, and safety margins
\ENDLOOP
\end{algorithmic}
\end{algorithm}

\subsection{STL Objective}
The optimisation objective is the STL robustness of the rollout. The same
three predicates from Section~III-B are used: minimum body height, bounded
body tilt, and eventual forward velocity. In simulation, the robustness is
computed from the trajectory generated by the perturbed ANYmal-C policy.
In hardware, the command-level objective uses a short-horizon predictive
surrogate over body height, body tilt, and forward velocity. This keeps
the hardware controller safe and lightweight while preserving the core
idea: choose the stochastic or command parameter that maximises STL
robustness margins.

\subsection{Why Adapt Only $\sigma^2$?}
\label{subsec:sigma_only}
The reported framework adapts only the action-noise variance $\sigma^2$.
This choice is deliberate and rests on three arguments.

\smallskip\noindent\textbf{Computational tractability.}
A search over the full kernel triplet $(\sigma^2, \lambda, h)$ would need
either a much larger wolf population or many more iterations to converge,
both of which break the available control-cycle budget. Restricting the
search to a single scalar keeps the problem one-dimensional. With this
restriction, GWO converges reliably with $N_w = 12$ wolves and
$I_\mathrm{GWO} = 20$ iterations, leaving enough time for the rollout
pass on the GPU.

\smallskip\noindent\textbf{Physical interpretability.}
$\sigma^2$ has a direct meaning: it controls how widely the sampled
joint targets spread around the nominal policy output. A larger
$\sigma^2$ encourages the planner to explore, which can help on harder
terrain. A smaller $\sigma^2$ keeps trajectories near the nominal, which
can help when the nominal is already safe. The GWO observes this effect
through the STL robustness score and adapts $\sigma^2$ accordingly,
which gives a tight and interpretable feedback loop.

\smallskip\noindent\textbf{Plug-in compatibility.}
Because only one scalar is changed at runtime, the framework can be
dropped onto any sampling-based controller that exposes a noise
variance, without rewriting the control stack or retraining the policy.
This is the key practical advantage of the design.

\smallskip
We acknowledge that restricting adaptation to $\sigma^2$ limits how much
the controller can change at runtime. Earlier formulations of GWO-SVPIO
can be extended to optimise full temporal-kernel parameters such as
temperature and bandwidth, or a per-joint diagonal covariance.
We treat this expansion as future work and discuss it again in
Section~\ref{sec:limitations} and the conclusion.

\section{Experimental Setup}

\subsection{Simulation Environment}
All simulation experiments use the ANYmal-C quadruped model in the
NVIDIA Newton physics engine (MuJoCo Warp solver, version 3.6) running
on a server with two NVIDIA L40S GPUs (46\,GB each).
The base policy was pre-trained using reinforcement learning on ANYmal-C
and is held fixed. GWO-SVPIO wraps this policy with an STL-guided
stochastic perturbation layer rather than retraining the policy.

\subsection{Terrain Classes}
Four terrain conditions are evaluated, covering a spectrum from benign
to friction-limited.

\smallskip\noindent\textbf{Flat.}
Friction $\mu = 0.75$, no external disturbances, zero slope.
This serves as the baseline reference condition.

\smallskip\noindent\textbf{Rough.}
Friction $\mu = 0.75$, random impulse forces with probability
10\,\% per step at magnitude 8.0\,N, zero slope.
This tests robustness to unpredictable external perturbations.

\smallskip\noindent\textbf{Slope.}
Friction $\mu = 0.75$, 10$^\circ$ incline with gravity tilted
accordingly, no external forces.
This tests simultaneous satisfaction of height, tilt, and velocity
predicates under gravitational bias.

\smallskip\noindent\textbf{Slippery.}
Friction $\mu = 0.15$, no external forces, zero slope.
This condition is designed as a hard benchmark: the low friction
coefficient prevents the robot from accelerating to $v^* = 0.25$\,m/s,
making the velocity predicate $\phi_v$ virtually unsatisfiable for the methods tested in this study under the fixed policy and target velocity.
We include it to characterise graceful degradation behaviour.

\subsection{Evaluation Protocol}
For each terrain, GWO-SVPIO collects 500 independent optimisation
scenarios. In each scenario, the optimiser starts from a randomly warmed
state and evaluates candidate noise variances through short rollouts of
60 simulation frames at 50\,Hz. The baseline methods are evaluated in
separate episodes using the same fixed ANYmal-C base policy and the
terrain-specific mean GWO-selected noise level. We report mean STL
robustness $\bar\rho$, satisfaction rate (fraction of scenarios or
episodes with $\rho > 0$), and mean selected noise variance
$\sigma^{*2}$ for GWO-SVPIO. Because the current code uses different
sample counts for the GWO expert collection and the baseline evaluation,
we use the simulation results primarily to assess method ranking and
robustness trends across terrain classes.

\subsection{Baselines}
We compare GWO-SVPIO against three baselines implemented around the same
fixed ANYmal-C base policy.
\begin{itemize}
\item \textbf{Pure Policy:} the base policy without added stochastic
perturbation.
\item \textbf{LP-MPPI-inspired baseline}~\cite{kicki2026}: the base
policy perturbed with temporally smoothed Gaussian joint-target noise
using a one-step low-pass filter.
\item \textbf{ColoredMPPI-inspired baseline}~\cite{vlahov2024low}: the
base policy perturbed with temporally correlated AR-style coloured noise.
\end{itemize}
We use the names LP-MPPI and ColoredMPPI for compactness, but the
simulation baselines should be interpreted as noise-colouring analogues
around a fixed locomotion policy rather than full reimplementations of
the original trajectory-level algorithms.

\subsection{GWO Hyperparameters}
Population size $N_w = 12$, iterations per optimisation
$I_\mathrm{GWO} = 20$, and search bound $\sigma^2 \in [0, 0.50]$.
The perturbation standard deviation used in the rollout is
$\sigma = \sqrt{\sigma^2}$. The GWO implementation stores auxiliary
fields named $\lambda$ and $h$ for compatibility with earlier kernel
experiments, but these fields are not active in the reported rollouts;
only $\sigma^2$ is used by the objective.

\subsection{STL Parameters}
For full reproducibility the complete STL reporting parameter set is:
$h_\mathrm{min} = 0.15$\,m,
$\theta_\mathrm{max} = 1.50$\,rad,
$v^* = 0.25$\,m/s,
$\kappa_s = 5.0$.
The hardware controller additionally uses stricter operational thresholds
for command limiting and emergency stopping, described in
Section~\ref{sec:hardware}.

\section{Simulation Results}
\label{sec:simresults}

\subsection{Main Benchmark}

\begin{table}[t]
\caption{Mean STL robustness $\bar\rho$ and satisfaction rate. GWO-SVPIO statistics are computed over 500 optimisation scenarios per terrain; baseline statistics are computed from separate baseline evaluation episodes. For GWO-SVPIO, $\sigma^{*2}$ is the mean selected action-noise variance. Best result per terrain in \textbf{bold}.}
\label{tab:main}
\centering
\setlength{\tabcolsep}{4pt}
\begin{tabular}{llccc}
\toprule
Terrain & Method & $\bar\rho$ & Sat.\,(\%) & $\sigma^{*2}$ \\
\midrule
\multirow{4}{*}{Flat}
 & Pure Policy   & $-0.046$ & $0.0$   & -- \\
 & LP-MPPI       & $-0.055$ & $30.0$  & -- \\
 & ColoredMPPI   & $-0.067$ & $20.0$  & -- \\
 & \textbf{GWO-SVPIO} & $\mathbf{+0.140}$ & $\mathbf{70.6}$ & 0.0011 \\
\midrule
\multirow{4}{*}{Rough}
 & Pure Policy   & $-0.040$ & $20.0$  & -- \\
 & LP-MPPI       & $-0.084$ & $30.0$  & -- \\
 & ColoredMPPI   & $-0.092$ & $30.0$  & -- \\
 & \textbf{GWO-SVPIO} & $\mathbf{+0.238}$ & $\mathbf{100.0}$ & 0.0008 \\
\midrule
\multirow{4}{*}{Slope}
 & Pure Policy   & $-0.891$ & $0.0$   & -- \\
 & LP-MPPI       & $-0.742$ & $0.0$   & -- \\
 & ColoredMPPI   & $-0.706$ & $0.0$   & -- \\
 & \textbf{GWO-SVPIO} & $\mathbf{+0.007}$ & $\mathbf{73.4}$ & 0.0070 \\
\midrule
\multirow{4}{*}{Slippery}
 & Pure Policy   & $-1.425$ & $0.0$   & -- \\
 & LP-MPPI       & $-1.564$ & $0.0$   & -- \\
 & ColoredMPPI   & $-1.910$ & $0.0$   & -- \\
 & \textbf{GWO-SVPIO} & $\mathbf{-0.627}$ & $\mathbf{0.0}$ & 0.0069 \\
\bottomrule
\end{tabular}
\end{table}

\begin{figure}[t]
\centering
\includegraphics[width=\columnwidth]{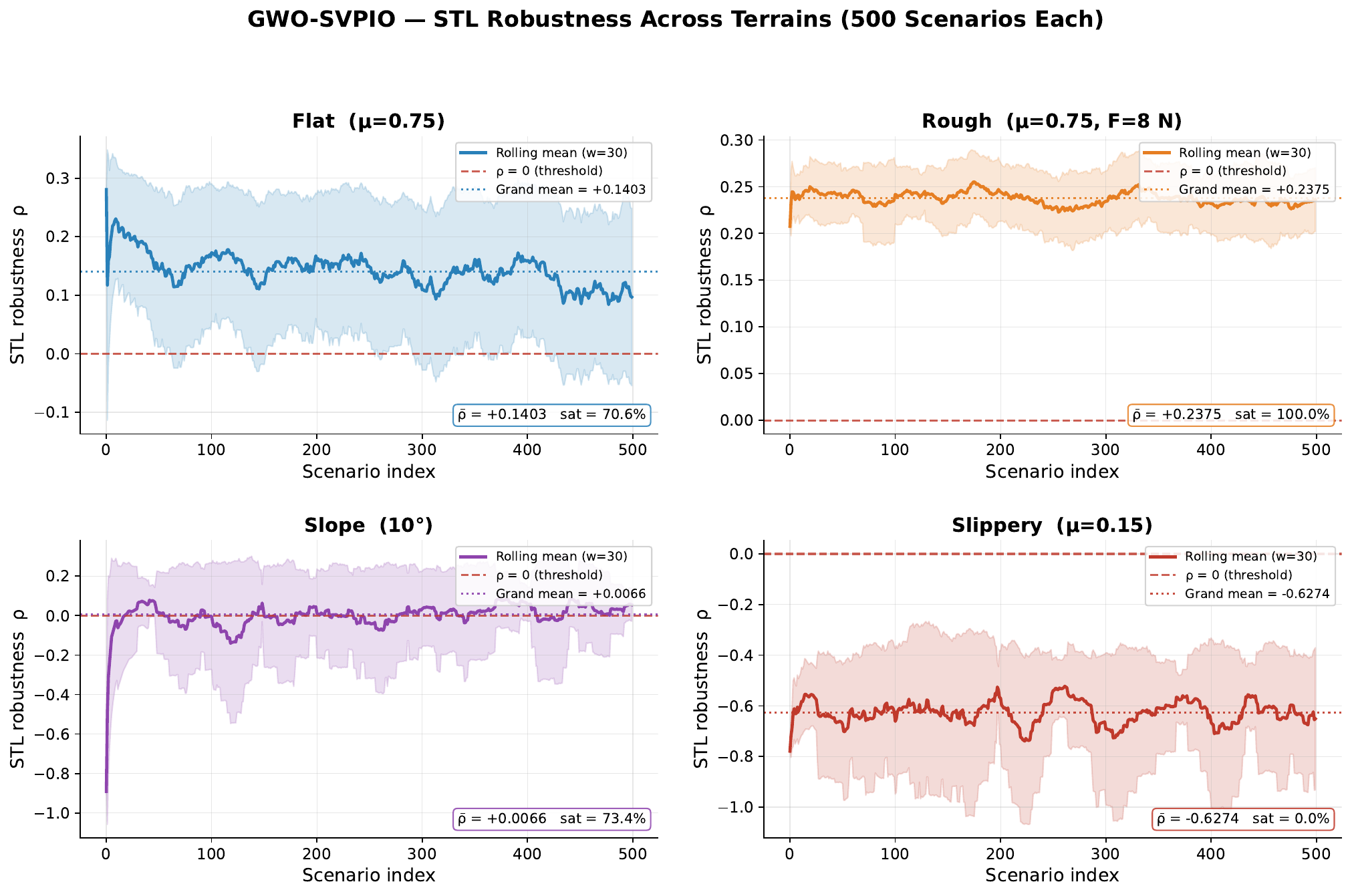}
\caption{Rolling-mean STL robustness $\rho$ over 500 scenarios for
GWO-SVPIO on each terrain. Shaded band: $\pm1\sigma$ rolling window
(window size 30). Red dashed line: satisfaction boundary $\rho = 0$.
Dotted line: grand mean $\bar\rho$.}
\label{fig:robustness}
\end{figure}

Table~\ref{tab:main} summarises the results.
Figs.~\ref{fig:robustness} and \ref{fig:baseline_flat}--\ref{fig:baseline_slippery}
provide the corresponding visualisations.

GWO-SVPIO is the only method that achieves positive mean robustness on
flat, rough, and slope terrain.
On rough terrain it attains a perfect satisfaction rate of 100\,\%,
which shows that the GWO consistently finds noise parameters that keep
the robot compliant despite random impulse forces.
On slope terrain all baselines fail completely ($\rho < 0$,
sat.\,$= 0\,\%$), while GWO-SVPIO achieves 73.4\,\% satisfaction.

The slippery terrain results require separate discussion.
All four methods produce sat.\,$= 0.0\,\%$, confirming that
$\mu = 0.15$ is below the friction threshold needed to satisfy $\phi_v$.
Despite this, GWO-SVPIO achieves $\bar\rho = -0.627$, compared to
$-1.425$, $-1.564$, and $-1.910$ for Pure Policy, LP-MPPI, and
ColoredMPPI respectively, a 56\% less negative robustness value than the next-best baseline.

\subsection{STL Robustness Traces}
Fig.~\ref{fig:robustness} presents the rolling-mean $\rho$ traces for
GWO-SVPIO on all four terrain classes.
The flat and rough traces stabilise after the first 20 episodes,
confirming that GWO converges reliably to the high-robustness region.
The slope trace oscillates around zero throughout the 500 episodes,
reflecting the marginal mean robustness of $\bar\rho = 0.007$ and the
difficulty of simultaneously satisfying all three predicates under
gravitational bias.
The slippery trace remains consistently below zero with a stable mean
near $-0.627$, indicating that the GWO has converged to the best
achievable parameter region but cannot overcome the fundamental friction
limitation.

\subsection{Method Comparison}
\begin{figure}[t]
\centering
\includegraphics[width=\columnwidth]{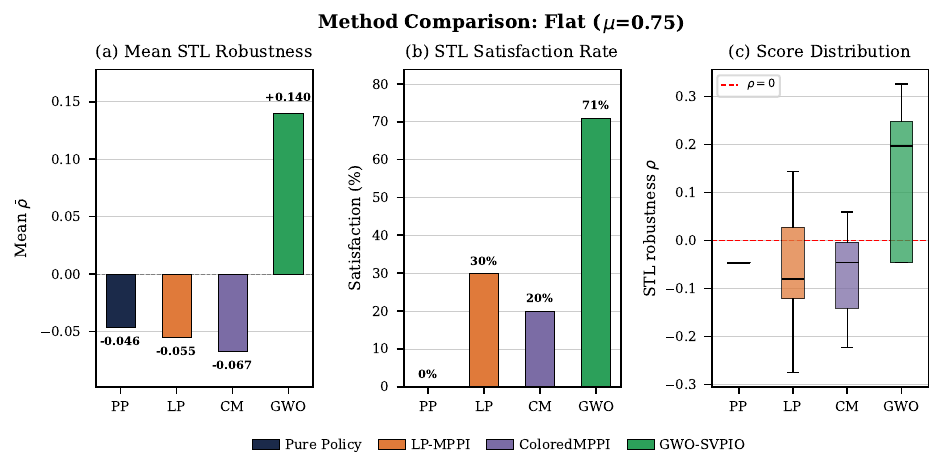}
\caption{Method comparison on flat terrain ($\mu = 0.75$).
PP = Pure Policy, LP = LP-MPPI, CM = ColoredMPPI, GWO = GWO-SVPIO.}
\label{fig:baseline_flat}
\end{figure}

\begin{figure}[t]
\centering
\includegraphics[width=\columnwidth]{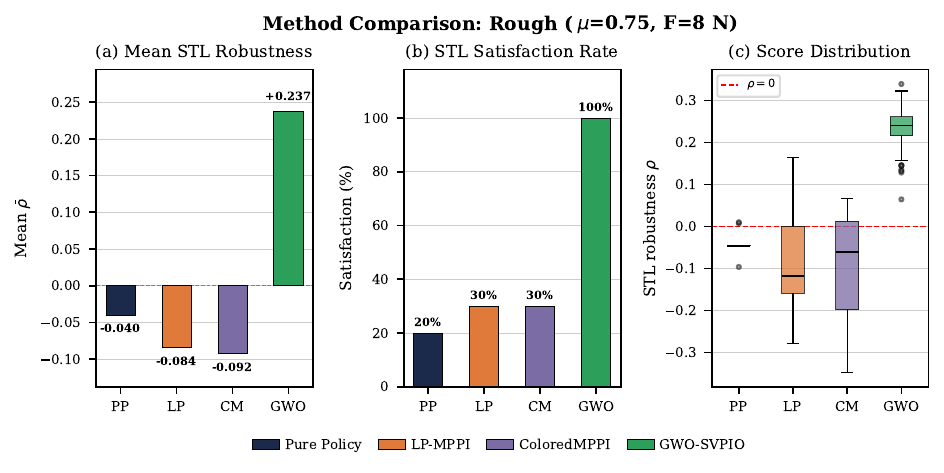}
\caption{Method comparison on rough terrain
($\mu = 0.75$, random impulse forces at 8.0\,N, 10\,\% probability).}
\label{fig:baseline_rough}
\end{figure}

\begin{figure}[t]
\centering
\includegraphics[width=\columnwidth]{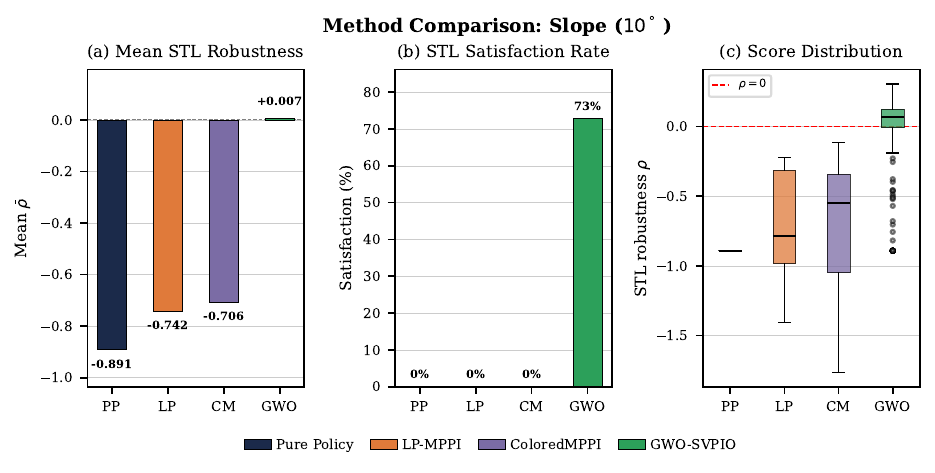}
\caption{Method comparison on slope terrain (10$^\circ$ incline).
All baselines achieve zero satisfaction; GWO-SVPIO reaches 73.4\,\%.}
\label{fig:baseline_slope}
\end{figure}

\begin{figure}[t]
\centering
\includegraphics[width=\columnwidth]{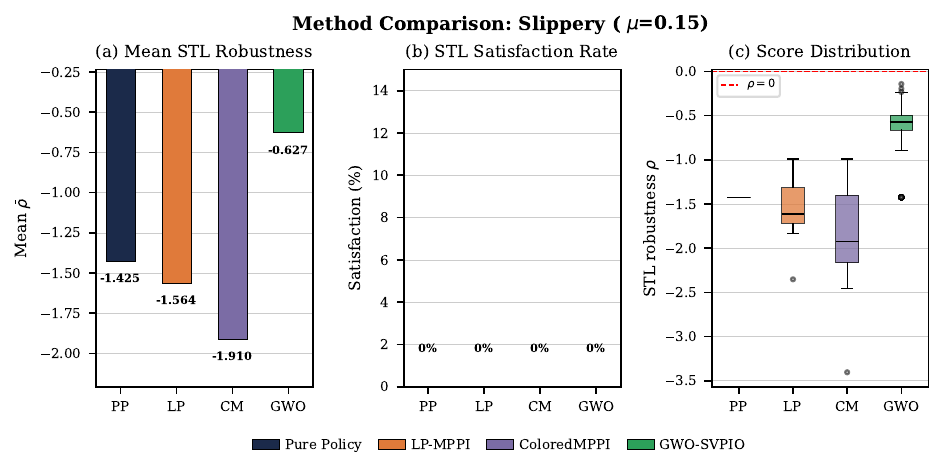}
\caption{Method comparison on slippery terrain ($\mu = 0.15$). All methods achieve zero satisfaction; GWO-SVPIO obtains the least-negative robustness value among the tested methods.}
\label{fig:baseline_slippery}
\end{figure}

Figs.~\ref{fig:baseline_flat}--\ref{fig:baseline_slippery} show the
full per-terrain comparison for mean robustness, satisfaction rate, and
score distributions.
GWO-SVPIO produces tightly concentrated positive distributions on flat
and rough terrain, while baselines show wide negative tails.
On slope, even GWO-SVPIO exhibits a long negative tail, which highlights
the remaining challenge of consistent slope traversal.
On slippery terrain all methods show entirely negative distributions;
however, GWO-SVPIO's distribution is shifted significantly toward zero.

\subsection{Noise-Variance Distributions}
\begin{figure*}[t]
\centering
\includegraphics[width=\textwidth]{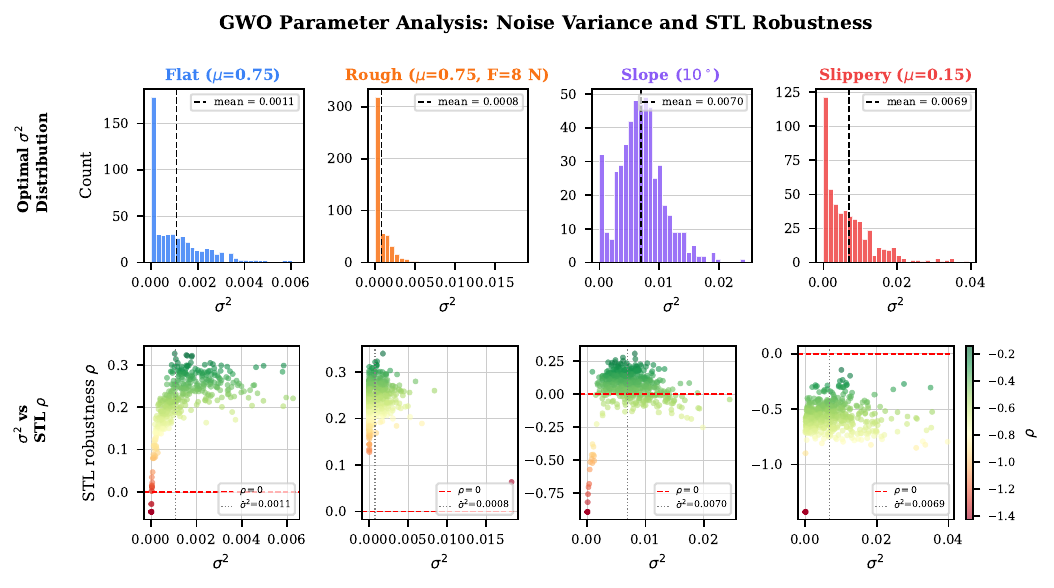}
\caption{Top row: optimal action-noise variance $\sigma^{*2}$
distributions per terrain. Bottom row: scatter of $\sigma^2$ vs STL
robustness $\rho$. Colour encodes $\rho$ value (red = negative, green =
positive). Dashed horizontal line: satisfaction boundary. Dotted vertical
line: mean $\sigma^{*2}$.}
\label{fig:params}
\end{figure*}

Table~\ref{tab:sigma_variance} reports the mean optimal GWO-selected action-noise
variance per terrain. Fig.~\ref{fig:params} shows the corresponding
$\sigma^2$ distributions and $\sigma^2$-vs-$\rho$ scatter plots for all
four terrains.

On slope terrain the GWO selects a larger noise variance
($\sigma^{*2} = 0.0070$) compared to flat terrain. The incline biases the
robot dynamics and makes it harder to satisfy the velocity predicate
while preserving height and posture margins, so additional stochastic
exploration can be beneficial. On rough terrain, by contrast, the
selected variance is smaller ($\sigma^{*2}=0.0008$), suggesting that
external impulse disturbances make large joint-target perturbations less
robust.

The scatter plots in the lower half of Fig.~\ref{fig:params} show how the
selected variance relates to STL robustness. On slippery terrain the
scatter remains negative across the explored variance range, confirming
that the friction-limited condition cannot satisfy $\phi_v$ under the
current policy and target velocity.

\begin{table}[t]
\caption{Mean GWO-selected action-noise variance across terrains.}
\label{tab:sigma_variance}
\centering
\begin{tabular}{lc}
\toprule
Terrain & $\sigma^{*2}$ \\
\midrule
Flat     & 0.0011 \\
Rough    & 0.0008 \\
Slope    & 0.0070 \\
Slippery & 0.0069 \\
\bottomrule
\end{tabular}
\end{table}

\section{Neural Policy Distillation}
\label{sec:distillation}

Running GWO online with $N_w = 12$ wolves and $I_\mathrm{GWO} = 20$
iterations per optimisation step is accurate but computationally heavy
for embedded robot platforms with limited GPU memory and power budget.
To address this, we distil the GWO expert into a compact student network
that maps robot state and terrain label directly to the expert-selected
action-noise variance $\sigma^{*2}$, bypassing the iterative GWO search
at runtime.

\subsection{Why Predict Only $\sigma^2$?}

The reported implementation uses $\sigma^2$ as the active stochastic
adaptation variable. Although the logging format retains auxiliary fields
from earlier kernel experiments, the rollouts and STL objective use only
the selected action-noise variance. The student network is therefore
trained to predict only $\sigma^{*2}$ directly from the robot observation
and terrain label. The auxiliary quantities $\lambda$ and $h$ are not
predicted by the student model in the present implementation; their
empirical means are stored only as fixed reference values in the saved
normalisation file.

\subsection{Architecture and Training}

The student network predicts the standardised expert target
\begin{equation}
\hat z_i = f_\theta\bigl([x_i;\, e_{\mathrm{terrain},i}]\bigr),
\end{equation}
where $x_i \in \mathbb{R}^{48}$ is the robot observation vector and
$e_{\mathrm{terrain},i} \in \{0,1\}^4$ is a one-hot terrain encoding.
The input dimension is therefore $48+4=52$. The target is the
standardised expert-selected variance,
\begin{equation}
z_i = \frac{\sigma_i^{*2} - \mu_{\sigma^2}}{s_{\sigma^2}},
\end{equation}
where $\mu_{\sigma^2}$ and $s_{\sigma^2}$ are computed from the
training data.

The network is a multilayer perceptron with hidden widths
$[256,128,64]$. Each hidden layer consists of a linear projection,
layer normalisation, ReLU activation, and dropout with probability
0.1. The output layer is linear and returns a single scalar
corresponding to the normalised $\sigma^{*2}$ target. The model has
55,681 trainable parameters.

The training dataset is constructed by concatenating expert data from
flat, rough, slope, and slippery terrain. Expert samples are ranked by
STL robustness, and the top 50\,\% are retained for student training.
This gives 1,000 samples in the reported experiments. The purpose of
this filtering is to emphasise high-quality GWO labels and reduce the
effect of low-robustness expert rollouts.

Both inputs and targets are standardised before training. To prioritise
high-robustness expert samples while avoiding negative loss weights, each
training sample is assigned a clipped and normalised robustness weight,
\begin{equation}
w_i =
\frac{\max(\rho_i, 0.01)}
{\frac{1}{N}\sum_{j=1}^{N}\max(\rho_j, 0.01)} .
\end{equation}
The student is trained using a weighted mean-squared error in the
standardised target space:
\begin{equation}
\mathcal{L}_{\sigma}
=
\frac{1}{N}
\sum_{i=1}^{N}
w_i
\left(
\hat{z}_i - z_i
\right)^2 .
\end{equation}

Training uses an 80/20 random train--validation split with seed 42.
The model is trained for 600 epochs using AdamW with learning rate
$10^{-3}$, weight decay $10^{-3}$, batch size 128, and a cosine
annealing learning-rate schedule with minimum learning rate $10^{-5}$.
The checkpoint with the lowest validation loss is retained.

\subsection{Results}

\begin{table}[t]
\caption{Student network configuration and prediction performance.}
\label{tab:student}
\centering
\begin{tabular}{lc}
\toprule
Quantity & Value \\
\midrule
Input dimension & 52 \\
Hidden widths & 256--128--64 \\
Output & $\sigma^{*2}$ \\
Trainable parameters & 55,681 \\
Training samples & 1,000 \\
Train/validation split & 80/20 \\
Epochs & 600 \\
Batch size & 128 \\
Optimizer & AdamW \\
Learning rate & $10^{-3}$ \\
Weight decay & $10^{-3}$ \\
Best validation loss & 0.281 \\
MAE on $\sigma^{*2}$ & $1.05 \times 10^{-3}$ \\
$R^2$ on $\sigma^{*2}$ & 0.617 \\
Inference time (L40S) & 0.12\,ms \\
\bottomrule
\end{tabular}
\end{table}

Table~\ref{tab:student} summarises the student network configuration
and performance. The model achieves $R^2 = 0.617$ on held-out scenarios,
meaning that it explains approximately 62\,\% of the variance in the
expert-selected action-noise variance. The MAE of
$1.05 \times 10^{-3}$ corresponds to approximately 17\,\% of the
observed $\sigma^{*2}$ range reported in Table~\ref{tab:sigma_variance},
rather than a relative error with respect to each individual target.

The reported inference time is measured as the average of 10,000
single-sample forward passes on the available CUDA device. It should
therefore be interpreted as L40S GPU inference latency rather than direct
on-board Go2 timing. The student network removes the iterative GWO search
and reduces runtime to a single 52-dimensional forward pass, making
embedded deployment plausible; direct timing on the Go2 on-board computer
is left for future work.

Algorithm~\ref{alg:student} shows the simulation-side runtime pipeline
when using the student network in place of GWO.

\begin{algorithm}
\caption{GWO-SVPIO with student network (simulation-side runtime)}
\label{alg:student}
\begin{algorithmic}[1]
\REQUIRE Robot state $x_0$, terrain label, student network $f_\theta$
\STATE Predict $\hat z \leftarrow f_\theta([x_0;\, e_\mathrm{terrain}])$
\STATE De-standardise $\hat z$ to obtain $\hat\sigma^2$
\STATE Perturb the fixed base-policy action with $\epsilon \sim \mathcal{N}(0,\hat\sigma^2 I)$
\STATE Apply or evaluate the resulting stochastic policy-improvement step
\RETURN Adapted action and predicted variance $\hat\sigma^2$
\end{algorithmic}
\end{algorithm}

\section{Hardware Validation}
\label{sec:hardware}

We validate GWO-SVPIO on a real Unitree Go2 Air quadruped.
Hardware tests cover flat ground only.
We leave slope, rough, and slippery hardware experiments for future
work, since these conditions need a controlled lab fixture and on-site
safety supervision that were not available at the time of submission.

\subsection{Platform and Setup}
The robot is a Unitree Go2 Air quadruped.
We connect to it through the local Wi-Fi access point at IP
\texttt{192.168.12.1} and use a WebRTC data channel to send commands
and receive state.
The state estimator runs on the Go2 on-board computer.
It returns body roll, pitch, yaw, linear velocities, body height, and
angular rates at $10$\,Hz.
We do not use low-level motor control.
All commands are high-level SportMode \texttt{Move} commands of the form
$(v_x, v_y, \dot\psi)$.
The control loop also runs at $10$\,Hz.

The test arena is a high-friction indoor laboratory floor; its friction coefficient was not directly measured.
A safety operator is present in every trial with a soft hand-stop.
Each trial lasts up to $10$\,s and ends earlier if the body angle
exceeds $0.35$\,rad or the body angular rate exceeds $1.20$\,rad/s.
The reported live STL robustness uses the same reporting parameters as
simulation: $h_\mathrm{min} = 0.15$\,m,
$\theta_\mathrm{max,report} = 1.50$\,rad,
$v^* = 0.25$\,m/s, and $\kappa_s = 5.0$.
For laboratory safety, the controller also uses stricter operational
thresholds: a soft posture threshold of $0.22$\,rad inside the
command-level objective and an emergency stop threshold of $0.35$\,rad.
The forward velocity cap is $v_{x,\max} = 0.60$\,m/s for all methods.

\subsection{Hardware Method Adaptation}
The Go2 Air exposes only high-level velocity commands through WebRTC. We therefore cannot run joint-level stochastic rollouts on hardware. The hardware baselines are command-level analogues of the simulated baselines rather than identical joint-level controllers. For a fair comparison, all four methods are deployed through the same high-level velocity interface.
At each control tick, every method picks a single forward velocity
scale $\alpha \in [0,1]$ and sends
$v_{x,\mathrm{cmd}} = \alpha \cdot v_{x,\max}$ to the robot.

\begin{itemize}
\item \textbf{MPPI / Pure Policy analogue:} a command-level MPPI baseline over high-level velocity-scale sequences. It samples unfiltered white-noise perturbations over $\alpha$, evaluates the same lightweight predictive objective, and applies the first element of the weighted MPPI sequence. This serves as the hardware analogue of the Pure Policy/MPPI baseline.
\item \textbf{LP-MPPI:} command-level rollouts over $\alpha$ sequences,
with white noise filtered through a one-pole low-pass filter
(smoothing factor $\beta = 0.75$).
\item \textbf{ColoredMPPI:} the same command-level rollouts as
LP-MPPI, but with an AR(1) coloured-noise process ($\rho_c = 0.85$).
\item \textbf{GWO-SVPIO:} a one-dimensional online Grey Wolf Optimizer
over $\alpha$.
At each tick, $N_w = 10$ wolves run $I_\mathrm{GWO} = 5$ iterations
with $\alpha \in [0.40, 1.00]$.
The fitness combines an STL-inspired term over predicted body height,
body tilt, and forward velocity, a forward-progress term, a
command-smoothness term, and a posture-risk term.
The STL term reuses the predicates of Eqs.~(2)--(4) and the smooth
robustness of Section~III-B.
\end{itemize}

For the command-level hardware analogues, MPPI uses 64 sampled
$\alpha$-sequences, horizon $H_\alpha = 12$, temperature
$\lambda = 0.20$, and noise standard deviation 0.12. LP-MPPI applies a
low-pass filter with $\beta = 0.75$, while ColoredMPPI uses an AR(1)
correlation coefficient $\rho_c = 0.85$. GWO-SVPIO uses $N_w = 10$ wolves
and $I_\mathrm{GWO}=5$ iterations with $\alpha \in [0.40,1.00]$.

This hardware deployment is reduced in scope compared with simulation:
the optimiser runs on a single supervisory variable, and the command-level
predictive model is reduced to a short-horizon forward-velocity
surrogate.
The deployment still preserves the core idea of the paper, namely an
online STL-aware adapter that maximises STL robustness margins on top
of a fixed base controller. Therefore, the hardware experiment should be interpreted as a real-time command-level transfer of the GWO-STL adaptation principle, not as a direct deployment of the simulation-level joint-target noise adaptation loop.
We keep all four methods on the same command-level interface so that
any difference between them comes from the adaptation strategy and not
from the actuation channel.

\subsection{Protocol}
We run $15$ trials per method, for a total of $60$ trials.
Each trial starts from a static stance with the robot facing forward.
We log state at $10$\,Hz, including roll, pitch, yaw,
$v_x^{\mathrm{est}}$, body height, $v_{x,\mathrm{cmd}}$, $\alpha$,
the live STL robustness $\rho_\mathrm{live}$, and the estimated forward distance obtained by integrating the onboard forward-velocity estimate.
For each trial we report the estimated travelled distance, mean forward velocity,
the final and mean STL robustness $\rho$, the minimum body height, and
the maximum body angle.
Across-method comparisons use Welch's t-test with Holm correction over
all six method pairs.

\subsection{Results}

\begin{table*}[t]
\caption{Real-robot command-level results on flat ground (Unitree Go2 Air, $15$
trials per method, $10$\,s per trial, $v_{x,\max} = 0.60$\,m/s).
Distance is estimated by integrating the onboard forward-velocity estimate.
Best result per column in \textbf{bold}. Significance against
GWO-SVPIO from Welch's t-test with Holm correction:
$^{\ast\ast}p < 0.01$, $^{\ast\ast\ast}p < 0.001$.}
\label{tab:hw_flat}
\centering
\setlength{\tabcolsep}{6pt}
\begin{tabular}{lccccc}
\toprule
Method & Est. dist. (m) & $\bar v_x$ (m/s) & $\rho_\mathrm{final}$
       & $h_\mathrm{min}$ (m) & $\theta_\mathrm{body,max}$ (rad) \\
\midrule
MPPI/Pure-Policy & $4.455 \pm 0.075^{\ast\ast\ast}$ & $0.443 \pm 0.008^{\ast\ast\ast}$ & $0.115 \pm 0.015^{\ast\ast}$ & $0.311 \pm 0.002$ & $0.046 \pm 0.006$ \\
LP-MPPI       & $4.686 \pm 0.065^{\ast\ast\ast}$ & $0.466 \pm 0.006^{\ast\ast\ast}$ & $0.126 \pm 0.012$            & $0.311 \pm 0.002$ & $0.044 \pm 0.003$ \\
ColoredMPPI   & $4.725 \pm 0.097^{\ast\ast\ast}$ & $0.471 \pm 0.009^{\ast\ast\ast}$ & $0.126 \pm 0.014$            & $0.311 \pm 0.002$ & $0.042 \pm 0.003$ \\
\textbf{GWO-SVPIO} & $\mathbf{5.028 \pm 0.070}$  & $\mathbf{0.501 \pm 0.007}$       & $\mathbf{0.132 \pm 0.008}$   & $0.310 \pm 0.002$ & $0.044 \pm 0.004$ \\
\bottomrule
\end{tabular}
\end{table*}

Table~\ref{tab:hw_flat} reports the mean and standard deviation of each
metric over $15$ trials per method.
All four methods completed all $60$ trials safely.
No trial triggered the emergency stop.
Every trial finished with positive STL robustness, so the trial-level
satisfaction rate is $100\,\%$ for all methods on flat ground.

The estimated travelled distance is the most direct end-task metric available from the onboard velocity log.
GWO-SVPIO reaches an estimated $5.028$\,m on average.
This is $0.573$\,m farther than the MPPI/Pure-Policy hardware analogue ($+12.9\,\%$),
$0.342$\,m farther than LP-MPPI ($+7.3\,\%$), and $0.303$\,m farther
than ColoredMPPI ($+6.4\,\%$).
All three differences are statistically significant
($p < 10^{-9}$, Holm-corrected).
LP-MPPI and ColoredMPPI are not significantly different from each other
($p = 0.22$).
The mean forward velocity follows the same ranking, with GWO-SVPIO at
$0.501$\,m/s, well above the velocity target $v^* = 0.25$\,m/s.

GWO-SVPIO also reaches the highest final STL robustness
($\rho_\mathrm{final} = +0.132$).
It is significantly higher than the MPPI/Pure-Policy hardware analogue ($p < 0.01$) but the gap to
LP-MPPI and ColoredMPPI in this metric is small and not significant
after correction.
The same pattern holds for the mean STL robustness over the trial.

Safety metrics are similar across all four methods.
The minimum body height stays around $0.310$\,m, which is more than
twice $h_\mathrm{min} = 0.15$\,m.
The maximum body tilt stays below $0.05$\,rad, well below both the reporting threshold $\theta_\mathrm{max,report}=1.50$\,rad and the operational emergency threshold of $0.35$\,rad.
GWO-SVPIO does not trade safety for speed: it sustains a higher forward
velocity within the same posture envelope.

\begin{figure}[t]
\centering
\includegraphics[width=\columnwidth]{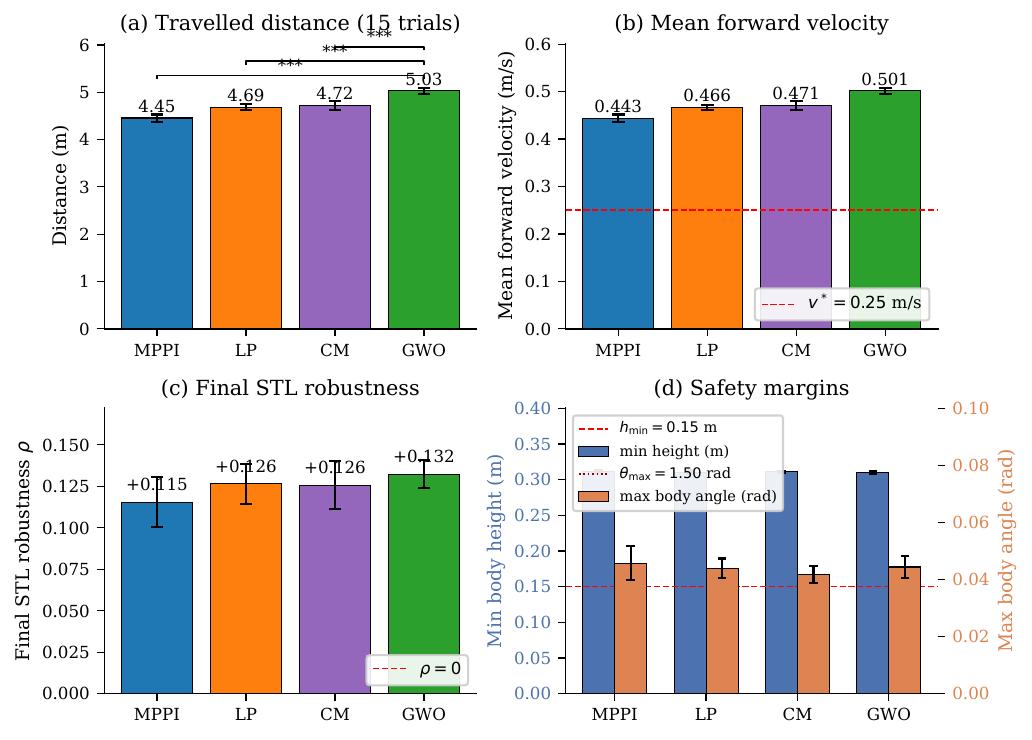}
\caption{Hardware summary on flat ground over $15$ trials per method.
(a) Estimated travelled distance with Holm-corrected significance bars.
(b) Mean forward velocity with the velocity target $v^* = 0.25$\,m/s.
(c) Final STL robustness $\rho$.
(d) Safety margins: minimum body height (left axis) and maximum body
angle (right axis), both well inside the safety bounds.}
\label{fig:hw_summary}
\end{figure}

\begin{figure}[t]
\centering
\includegraphics[width=\columnwidth]{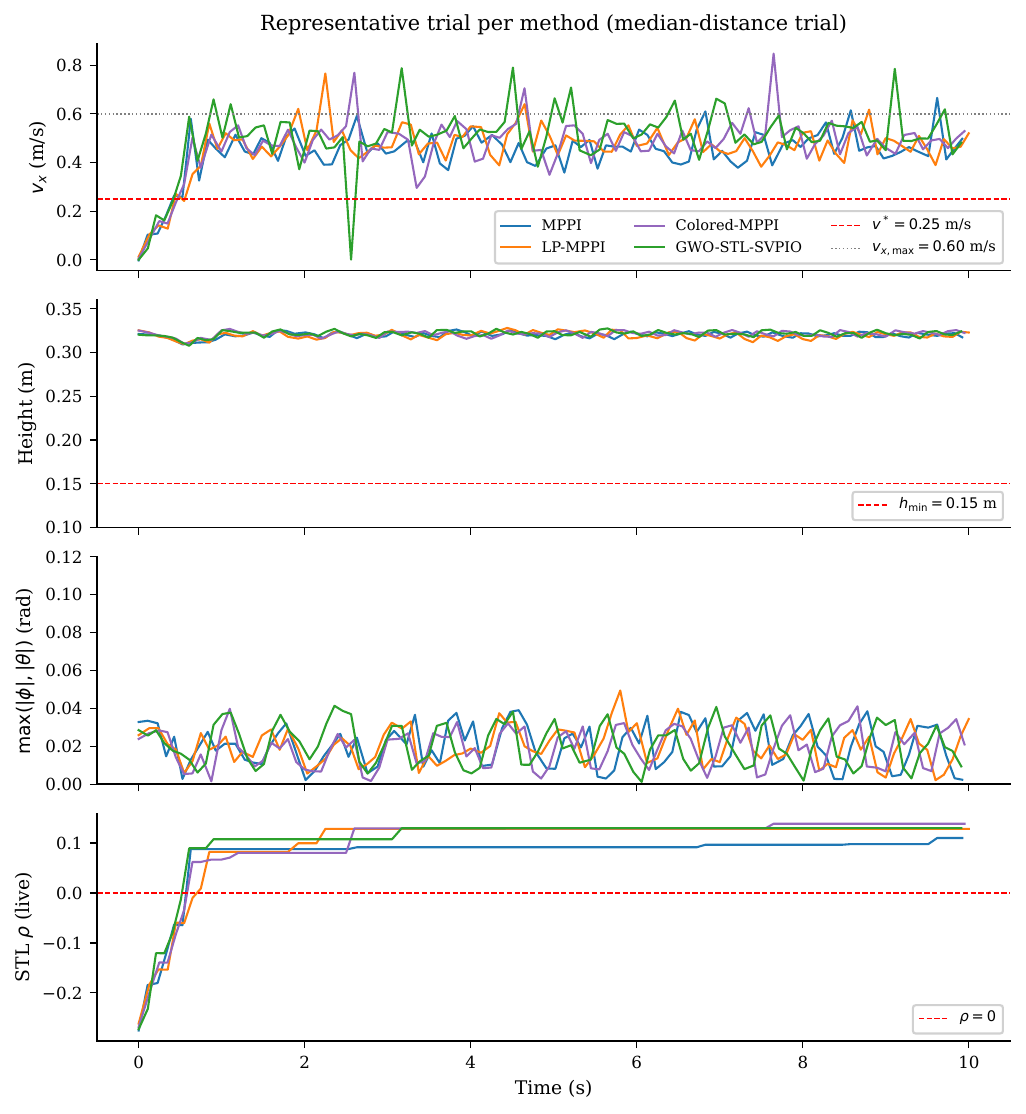}
\caption{Representative single-trial traces on hardware
(median-distance trial per method).
From top to bottom: forward velocity $v_x$, body height,
maximum tilt $\max(|\phi|, |\theta|)$, and live STL robustness $\rho$.
Red dashed lines mark $v^*$, $v_{x,\max}$, $h_\mathrm{min}$,
and the satisfaction boundary $\rho = 0$. All body-tilt traces remain far below the operational emergency threshold of 0.35 rad.}
\label{fig:hw_traces}
\end{figure}

Fig.~\ref{fig:hw_summary} compares the four methods on the four key
metrics with significance bars.
Fig.~\ref{fig:hw_traces} shows one representative trial per method,
chosen as the trial with the median travelled distance for that method.
The forward-velocity trace shows that GWO-SVPIO ramps up earlier and
runs closer to $v_{x,\max}$ for longer.
The body-height and body-tilt traces stay within the safety bounds for
all four methods over the full trial.

\subsection{GWO Behaviour on Hardware}
\begin{figure}[t]
\centering
\includegraphics[width=\columnwidth]{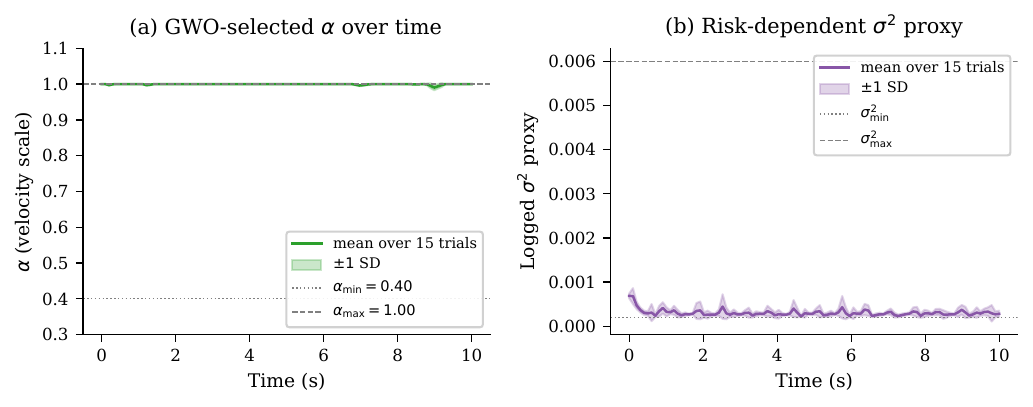}
\caption{Hardware GWO behaviour over $15$ trials of GWO-SVPIO.
(a) Optimiser-selected velocity scale $\alpha$ (mean over $15$ trials,
shaded $\pm 1$\,SD).
(b) Risk-dependent $\sigma^2$ proxy logged for continuity with the
simulation results.}
\label{fig:hw_gwo}
\end{figure}

Fig.~\ref{fig:hw_gwo} shows two GWO-specific signals across all $15$
trials of GWO-SVPIO.
The optimiser keeps $\alpha$ saturated near the upper bound
$\alpha_{\max} = 1.00$ for most of the trial.
This means that on flat ground the STL-aware fitness rewards moving
near the velocity cap, and GWO converges to that decision quickly.
The risk-dependent $\sigma^2$ proxy is logged only for continuity with
the simulation notation. It is not the hardware decision variable; the
hardware optimiser acts on $\alpha$. The proxy stays in the lower part of
its logging range, consistent with the fact that the flat-ground trials
remain far from the operational safety limits.

\subsection{Sim-to-Real Consistency}
Table~\ref{tab:sim2real} compares the flat-ground method ranking in
simulation and hardware. The numbers should not be interpreted as a
direct one-to-one transfer of the same controller. Simulation uses
ANYmal-C with joint-target perturbations around a fixed base policy,
whereas hardware uses Unitree Go2 Air with command-level velocity-scale
adaptation. The two settings also differ in duration, robot morphology,
state distribution, and actuation interface.

Despite these differences, the qualitative ranking is consistent:
GWO-SVPIO is the best method in both settings. The hardware satisfaction
rate is $100\,\%$ for all methods because the flat-ground Go2 task starts
from a static stance and is less challenging than the randomised
simulation scenarios. The appropriate claim is therefore not that the
full simulation controller is deployed unchanged, but that the
STL-guided GWO adaptation principle preserves its flat-ground ranking
when transferred to a safe command-level hardware interface.

\begin{table}[t]
\caption{Qualitative sim-to-real ranking comparison on flat ground. The first row denotes the Pure Policy baseline in simulation and its command-level MPPI/Pure-Policy analogue on hardware.
Simulation uses ANYmal-C with joint-target perturbations; hardware uses
Unitree Go2 Air with command-level velocity-scale adaptation. Values are
not directly comparable and are included to compare method ranking.}
\label{tab:sim2real}
\centering
\begin{tabular}{p{0.28\columnwidth}cccc}
\toprule
Method & $\bar\rho_\mathrm{sim}$ & Sat.\,sim
       & $\rho_{\mathrm{final,hw}}$  & Sat.\,hw \\
\midrule
Pure / MPPI-Pure analogue & $-0.046$ & $0.0\,\%$  & $+0.115$ & $100\,\%$ \\
LP-MPPI       & $-0.055$ & $30.0\,\%$ & $+0.126$ & $100\,\%$ \\
ColoredMPPI   & $-0.067$ & $20.0\,\%$ & $+0.126$ & $100\,\%$ \\
\textbf{GWO-SVPIO} & $\mathbf{+0.140}$ & $\mathbf{70.6\,\%}$
                   & $\mathbf{+0.132}$ & $\mathbf{100\,\%}$ \\
\bottomrule
\end{tabular}
\end{table}

\subsection{Limitations of the Hardware Study}
The hardware study has three known limitations.
First, the test set covers only flat ground.
Slope, rough, and slippery hardware tests are out of scope here.
We list these as the next experimental milestone.
Second, the Go2 Air uses only high-level velocity commands, so the
on-robot GWO is one-dimensional and works at the command level.
The simulation-level joint-target noise adaptation is validated only in
simulation.
Third, the trial budget is short ($10$\,s).
Long-horizon effects such as battery droop and slow drift are not
captured.
We see this hardware study as a first-stage real-robot validation of the
GWO-STL adaptation principle in command space, and we point to the
limitations above as the natural next step.

\section{Discussion}

\subsection{Limitations of the Adaptive Framework}
\label{sec:limitations}
We bring together the main limitations of the framework here, in
addition to those already discussed for slope and slippery terrain.

\smallskip\noindent\textbf{Single-parameter adaptation.}
The framework adapts only the action-noise variance $\sigma^2$
(see Section~\ref{subsec:sigma_only}). This keeps the search fast and
stable, but limits how much the controller can change at runtime.
The temperature $\lambda$ and the kernel bandwidth $h$ are held at
fixed values. A joint search over all three would likely improve
performance on harder terrain, at the cost of a larger wolf population
or more iterations per step.

\smallskip\noindent\textbf{Known GWO weaknesses.}
The standard GWO has documented weaknesses, including premature
convergence on multimodal landscapes, sensitivity to population size,
and limited theoretical convergence guarantees~\cite{liu2024review}.
In our setting the fitness landscape is smooth and roughly unimodal in
$\sigma^2$, which mitigates these concerns. On more complex tasks the
landscape could become multimodal, in which case a restart mechanism
or a more exploration-friendly optimiser would be useful.

\smallskip\noindent\textbf{Optimiser dependence.}
The broader adaptive exploration framework does not require GWO. CMA-ES,
PSO, golden-section search, or even a small Bayesian-optimisation
surrogate could play the same role, with different trade-offs in
sample efficiency and runtime cost. We chose GWO because it is simple
to implement, needs no covariance matrix, and maps naturally onto the
GPU rollout budget. A systematic comparison of alternative optimisers
within the same framework is part of future work.

\subsection{Why Does GWO Help on Rough Terrain?}
The 100\,\% satisfaction rate on rough terrain is the most striking
result of this study.
Rough terrain applies random impulse forces that momentarily increase
the required control authority.
The GWO responds by selecting a \emph{lower} noise variance
($\sigma^{*2} = 0.0008$) compared to flat terrain.
This may appear counterintuitive, but it is consistent with the STL
height predicate: smaller noise keeps trajectories closer to the
nominal, which avoids large deviations that would violate
$h > h_\mathrm{min}$ under external disturbance.

\subsection{Limitations on Slope Terrain}
Although GWO-SVPIO achieves 73.4\,\% satisfaction on slope (a result
no baseline can match), the mean $\bar\rho$ is only 0.007.
Two factors contribute to this.
First, the slope tilts the gravity vector, which makes the velocity
predicate $\phi_v$ harder to satisfy at the same time as the height
predicate.
Second, the ANYmal-C base policy was trained in flat-ground conditions,
so its behaviour is sub-optimal on slopes, which leaves less room for
variance adaptation to improve the rollout robustness.

\subsection{The Slippery Terrain as an Open Benchmark}
The slippery terrain ($\mu = 0.15$) serves a dual purpose in this study.
Scientifically, it identifies the friction threshold below which the STL
velocity predicate becomes unsatisfiable: with $v^* = 0.25$\,m/s and
$\mu = 0.15$, the peak attainable forward velocity is insufficient to trigger $\phi_v$ within the simulated episode.
Practically, it provides a reproducible, fully parameterised benchmark
for future work.
We suggest that these parameters may serve as a useful failure-mode test for future STL-constrained locomotion studies.
Possible directions include reducing $v^*$ for slippery conditions or
incorporating adaptive STL specifications that update $v^*$ based on
estimated friction.

\subsection{Student Network Fidelity and Limitations}
The student network achieves $R^2 = 0.617$ on held-out scenarios.
This value should be read as the student capturing the general trend
of the GWO expert with a moderate accuracy, rather than reproducing
each expert sample exactly. This is consistent with the design choice
of the framework: GWO is a stochastic search, and its converged
$\sigma^{*2}$ varies even for very similar initial states, so a single
forward-pass surrogate cannot match every label.
The practical impact is limited.
The MAE of $1.05 \times 10^{-3}$ is approximately 17\,\% of the observed
$\sigma^{*2}$ range in Table~\ref{tab:sigma_variance}.
This error is small relative to the terrain-dependent spread of the
GWO-selected variance. The student therefore acts as a lightweight
scalar predictor that recovers the right operating region for each
terrain, while the iterative GWO search remains available when stricter
fidelity is needed.
Two further limitations deserve mention.
First, the one-hot terrain encoding assumes the terrain class is known
at runtime; a natural extension is to infer it from onboard sensors.
Second, the training set of 1\,000 scenarios covers four discrete terrain
types; deployment on novel terrains may require fine-tuning or
domain-randomised retraining.

\subsection{Computational Cost}
Running $12$ wolves for $20$ iterations per optimisation step adds a fixed
computational overhead on the L40S GPU.
The student network removes this iterative search and reduces runtime to
a single 52-dimensional forward pass requiring $0.12$\,ms on L40S. The
forward pass is small (55,681 parameters), making embedded deployment
plausible; however, direct on-board timing on the Go2 computer is left for
future work.

\subsection{Open-Source Release}
A Github repository containing the code, datasets, and pretrained
student network weights will be made available during review, and the
full repository will be released upon acceptance.
%To support reproducibility and future research, we will release the
%complete training code, the pre-trained student network weights
%(\texttt{best\_student.pt}, 223\,KB), the full 2\,000-scenario GWO
%dataset, and normalisation statistics.
%The slippery terrain configuration ($\mu = 0.15$,
%$v^* = 0.25$\,m/s, $h_\mathrm{min} = 0.15$\,m) is provided as a
%standardised reproducible benchmark for future work on
%STL-constrained locomotion.

\section{Conclusion}
We presented GWO-SVPIO, an STL-guided Grey Wolf adaptation framework for
safe quadruped locomotion. In simulation, the method adapts the
stochastic action-noise variance around a fixed ANYmal-C locomotion
policy, using STL robustness as the GWO fitness. Across the four terrain classes, GWO-SVPIO achieves the strongest overall robustness ranking among the tested simulation baselines, including 100\% STL satisfaction on rough terrain over 500 scenarios and positive mean
robustness on slope terrain, where all tested baselines fail.

The slippery terrain remains unsatisfied by all methods, but GWO-SVPIO
achieves the least-negative robustness and therefore degrades most
gracefully under severe friction limitation. We introduce this slippery
setting as a reproducible failure-mode benchmark for future STL-guided
locomotion research. To reduce runtime cost, we distil the GWO expert
into a compact 55,681-parameter student network that predicts
$\sigma^{*2}$ with $R^2 = 0.62$ and $0.12$\,ms single-sample inference
latency on an L40S GPU.

On a real Unitree Go2 Air quadruped, a command-level deployment of the
same GWO-STL adaptation principle optimises a velocity scale $\alpha$ and
is evaluated over $60$ flat-ground trials. Under the same velocity cap,
GWO-SVPIO travels farther than the MPPI/Pure-Policy, LP-MPPI, and
ColoredMPPI command-level analogues while maintaining comparable
body-height and body-tilt margins. These hardware results should be
interpreted as a real-robot command-level validation of the adaptation
principle, not as a direct deployment of the simulation-level
joint-target noise adaptation loop.

\smallskip\noindent\textbf{Limitations.}
The framework adapts only a single scalar variance $\sigma^2$. This
keeps the search fast and stable but limits how much the controller can
change at runtime. The standard GWO can also suffer from premature
convergence on multimodal landscapes~\cite{liu2024review}, a risk that
grows with terrain complexity. The hardware study in this paper covers
flat ground only.

\smallskip\noindent\textbf{Future work.}
We see four immediate directions.
First, expanding the search to the full $(\sigma^2, \lambda, h)$ kernel
or to a per-joint diagonal covariance, which would lift the
single-parameter limit.
Second, swapping GWO for alternative optimisers such as CMA-ES, PSO, or
a small Bayesian surrogate; because the framework is optimiser-agnostic,
this can be done without changing the surrounding architecture.
Third, integration with learned terrain estimation so that the one-hot
terrain label is replaced by an onboard prediction.
Fourth, hardware experiments on slope, rough, and slippery surfaces
on the Unitree Go2 Air, with a controlled lab fixture and on-site
safety supervision.

\bibliographystyle{IEEEtran}
\bibliography{references}

\end{document}